\documentclass[letterpaper]{article} 
\usepackage{aaai2027}  
\usepackage[hyphens]{url}  
\usepackage{graphicx} 
\usepackage{natbib}  
\usepackage{caption} 
\usepackage{algorithm}
\usepackage{algorithmic}
\usepackage{amsfonts}
\usepackage{amsmath}
\usepackage{multirow}
\usepackage{xcolor} 
\usepackage{newfloat}
\usepackage{listings}
\DeclareCaptionStyle{ruled}{labelfont=normalfont,labelsep=colon,strut=off} 
\floatstyle{ruled}
\newfloat{listing}{tb}{lst}{}
\floatname{listing}{Listing}

\usepackage{booktabs}

\title{Privileged Semantic Information Bottleneck for Efficient Low-Light Image Enhancement}
\author{
    Lidong Xie\textsuperscript{\rm 1},
    Ju Dai\textsuperscript{\rm 3}\corresponding,
    Yang Shen\textsuperscript{\rm 4},
    Wei Zhou\textsuperscript{\rm 5},
    Feng Zhou\textsuperscript{\rm 6},
    Zhen Song\textsuperscript{\rm 3},
    Junjun Pan\textsuperscript{\rm 1,2}\corresponding
}

\affiliations{
    \textsuperscript{\rm 1}State Key Laboratory of Virtual Reality Technology and Systems, Beihang University, Beijing, China\\
    \textsuperscript{\rm 2}Data Science and Intelligent Computing Laboratory, Beihang University, Hangzhou, Zhejiang, China\\
    \textsuperscript{\rm 3}Pengcheng Laboratory, Shenzhen, China\\
    \textsuperscript{\rm 4}Beijing Normal University, Beijing, China\\
    \textsuperscript{\rm 5}Cardiff University, Cardiff, United Kingdom\\
    \textsuperscript{\rm 6}North China University of Technology, Beijing, China\\
    xielidong@buaa.edu.cn, daij@pcl.ac.cn, shenyang@bnu.edu.cn, zhouw26@cardiff.ac.uk,\\
    zhoufeng@ncut.edu.cn, songzh01@pcl.ac.cn, pan\_junjun@buaa.edu.cn
}

\begin{document}

\maketitle

\begin{abstract}
Low-light image enhancement (LLIE) remains challenging due to the severe ambiguity in under-exposed observations, where local image evidence is often insufficient for recovering reliable structures, textures, and illumination layouts. Recent methods leverage foundation models to provide semantic priors, but typically inject high-dimensional pretrained features into enhancement networks, introducing task-irrelevant semantics, backbone-specific fusion designs, and substantial computational overhead. In this paper, we propose \textbf{PSIB}, a Privileged Semantic Information Bottleneck framework for efficient LLIE. Instead of directly using foundation-model features, PSIB treats them as privileged information available only during training and compresses enhancement-relevant semantics into a compact stochastic bottleneck posterior. A teacher network learns this privileged posterior with access to frozen foundation-model embeddings, while a lightweight student prior generator predicts the posterior from the low-light image alone. The decoded student latent serves as a compact bottleneck prior and modulates existing LLIE backbones through lightweight adapters. During deployment, PSIB requires neither the foundation model nor the teacher network. Extensive experiments on paired and unpaired LLIE benchmarks show that PSIB consistently improves diverse enhancement backbones with only \textbf{27K} additional parameters and negligible computational overhead, demonstrating the effectiveness, compactness, and reusability of the learned prior.
\end{abstract}

\begin{figure}[t]
\centering
\includegraphics[width=1\columnwidth]{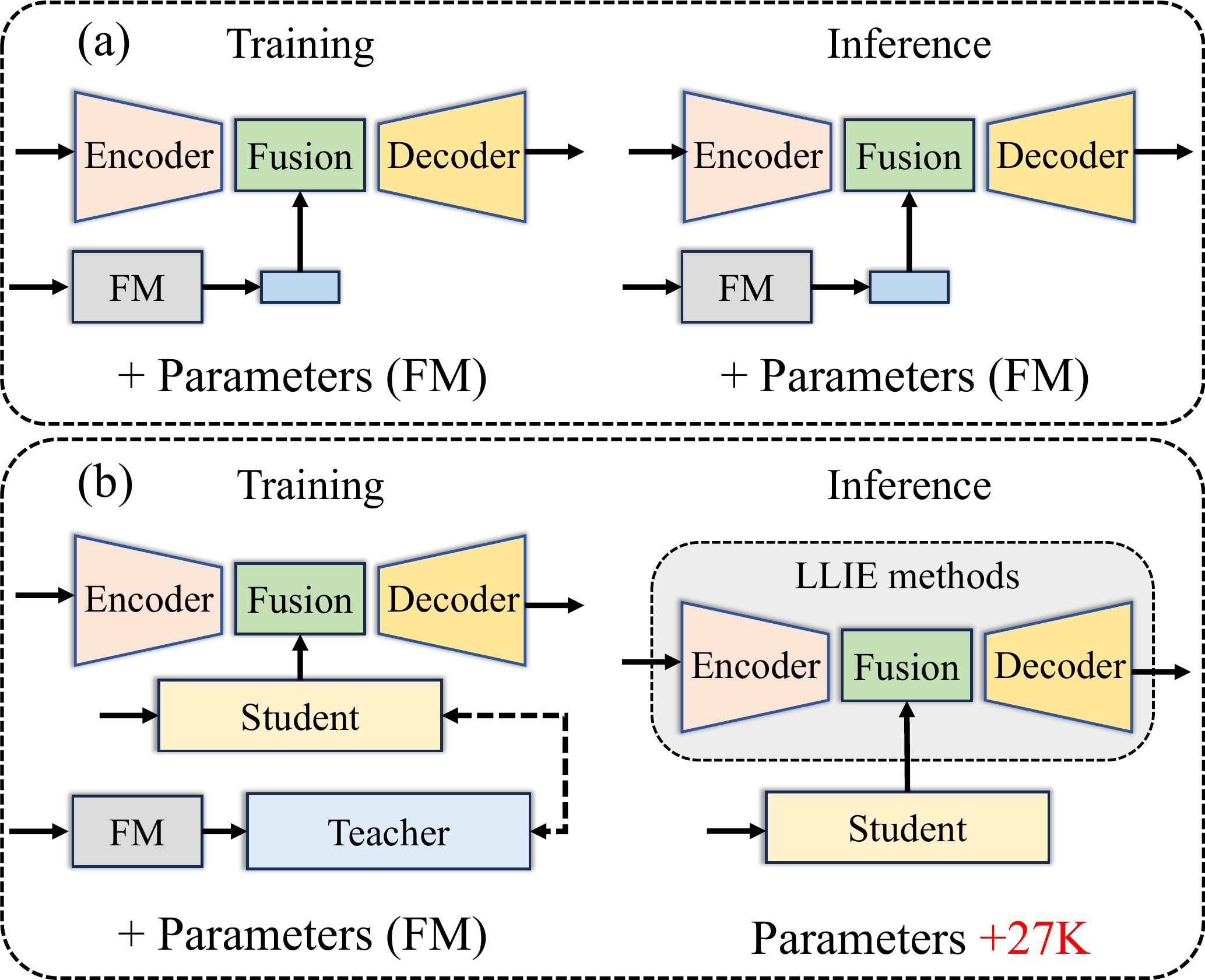}
\caption{
Comparison of semantic-guided LLIE frameworks.
(a) Existing methods directly inject high-dimensional features from foundation models (FM) into enhancement networks, introducing computational overhead and backbone-specific fusion designs.
(b) PSIB uses foundation-model semantics only as privileged information during training and distills them into a compact bottleneck prior. During inference, the student prior generator modulates the LLIE backbone without invoking any foundation model.
}
\label{intro}
\end{figure}

\section{Introduction}

Low-light image enhancement (LLIE) aims to recover visually pleasing and structurally faithful images from under-exposed observations. It is a fundamental problem in low-level vision with broad applications in mobile photography, autonomous driving, surveillance, and nighttime visual perception. Despite substantial progress achieved by Retinex-based models, CNNs, Transformers, and diffusion-based approaches~\cite{RetinexFormer,CIDNet,LLFormer,SNR,DiffLL,FourierDiff}, LLIE remains highly challenging due to its severely ill-posed nature. In extremely dark regions, local image evidence is often insufficient to infer reliable textures, object boundaries, and illumination layouts. As a result, existing methods may suffer from over-enhancement, color shifts, structural distortions, or over-smoothed details, especially in complex scenes where low-level cues are heavily degraded.

A natural way to reduce such ambiguity is to introduce high-level semantic priors. Earlier works exploit semantic segmentation maps or auxiliary high-level networks, while recent studies leverage large-scale pretrained or foundation models, such as CLIP~\cite{Clip}, BLIP~\cite{Blip}, and SAM~\cite{SAM}, to provide visual-semantic guidance. These models encode rich contextual and structural knowledge and have shown potential for improving perceptual quality and semantic consistency in LLIE. However, most existing methods follow a direct semantic injection paradigm (Fig.~\ref{intro}(a)), where high-dimensional pretrained features are extracted from a frozen model and fused into an enhancement network through concatenation, modulation, or cross-attention.

\begin{figure}[t]
\centering
\includegraphics[width=1\columnwidth]{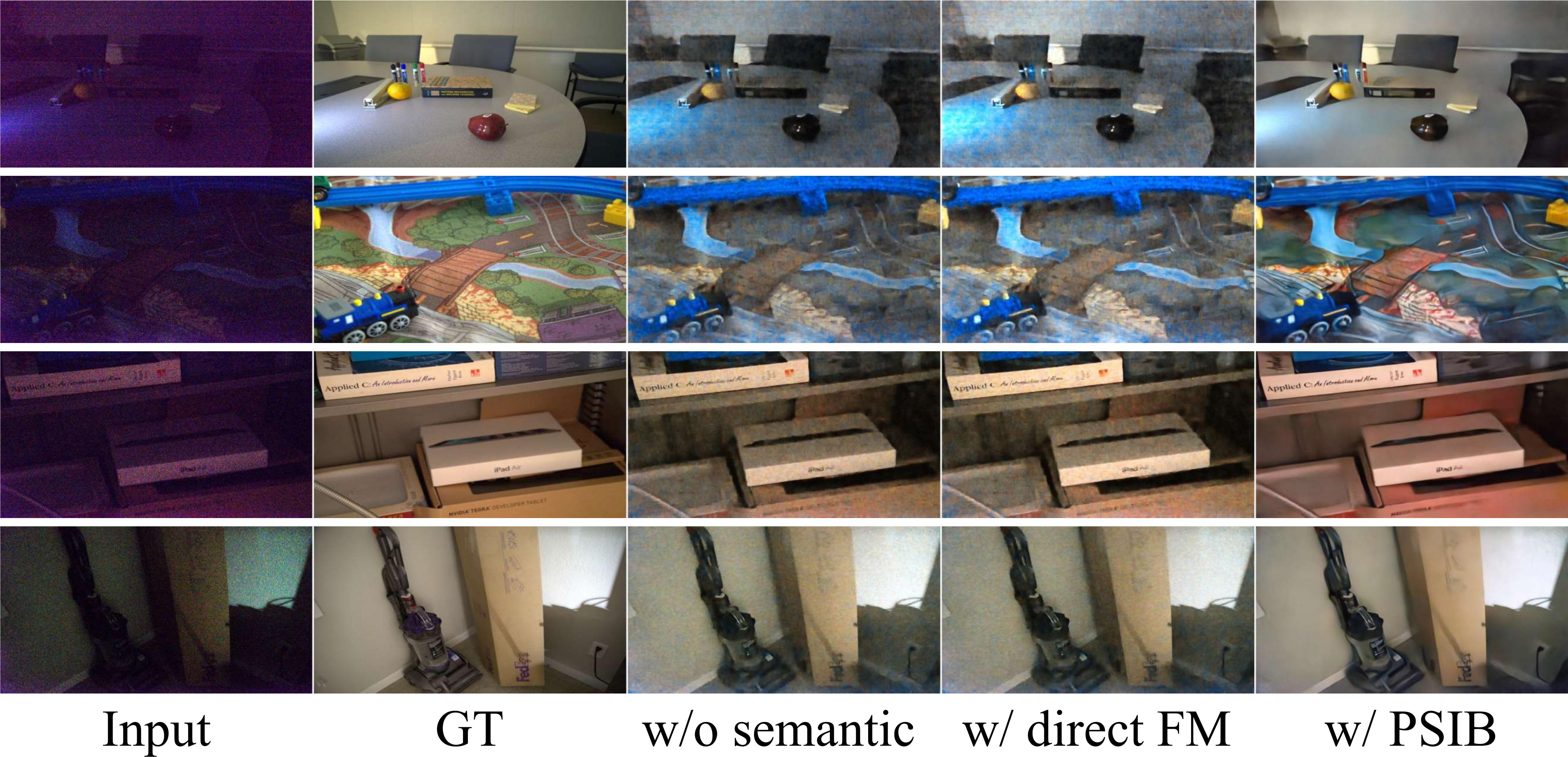}
\caption{Comparison of semantic prior usage strategies for LLIE. Direct FM fusion may introduce color shifts and structural artifacts, while PSIB uses a compact bottleneck prior to achieve more consistent illumination and cleaner structures.}
\label{semantic}
\end{figure}

Although intuitive, direct semantic injection is not ideal for LLIE. First, foundation-model representations contain substantial task-irrelevant information, including category-level concepts, global context, and recognition-oriented semantics. Injecting such redundant features may introduce color bias, texture artifacts, or inconsistent local structures. Second, repeatedly extracting and fusing foundation-model features incurs considerable computational overhead. Third, semantic fusion is often tightly coupled with a specific enhancement backbone, making the extracted knowledge difficult to reuse across different LLIE architectures. As shown in Fig.~\ref{semantic}, direct FM fusion may introduce color shifts or structural artifacts in challenging low-light scenes. These limitations raise a key question: \emph{what form of semantic information is actually needed for low-light enhancement?}

Our key insight is that useful foundation-model knowledge 
for LLIE can be retained in a compact representation. 
Unlike recognition tasks that require full category-level 
understanding, LLIE mainly benefits from degradation-sensitive 
structural cues, such as under-exposed object boundaries, 
local texture continuity, and coarse illumination layouts. 
Rather than optimizing foundation-model feature fusion, 
our goal is to eliminate foundation-model inference while 
preserving enhancement-relevant knowledge. This motivates learning a compact semantic prior via an information bottleneck.

In this paper, we propose \textbf{PSIB}, a \textbf{P}rivileged \textbf{S}emantic \textbf{I}nformation \textbf{B}ottleneck framework for efficient low-light image enhancement. PSIB treats foundation-model semantics as privileged information available only during training. A teacher network uses frozen foundation-model features to learn a compact stochastic bottleneck representation that captures enhancement-relevant semantic guidance. A lightweight student prior generator is then trained to predict this bottleneck representation from the low-light image alone. Thus, semantic knowledge from large foundation models is transferred into a compact module without requiring foundation-model inference during deployment.

Different from conventional feature-level distillation or direct semantic injection, PSIB distills semantic knowledge at the posterior level. The student is encouraged to approximate the teacher's privileged bottleneck distribution while being explicitly constrained to maintain a compact information capacity. This prevents the student from simply copying low-level image details and encourages it to retain task-sufficient semantic guidance. At inference time, the student predicts a compact bottleneck prior, which modulates existing LLIE backbones through lightweight adapters. This design decouples semantic prior learning from backbone design and allows the distilled prior to be reused across different enhancement architectures.

Our contributions are summarized as follows:
\begin{itemize}
    \item We formulate foundation-model-guided LLIE as a privileged semantic information bottleneck problem, shifting semantic prior usage from direct feature injection to compact posterior learning.
    \item We propose a posterior-level semantic distillation framework that transfers foundation-model-guided teacher knowledge to a lightweight student prior generator, enabling semantic-guided enhancement without foundation models during inference.
    \item We design a compact bottleneck prior generator and 
    lightweight prior adapters, enabling the distilled semantic 
    prior to be reused across diverse LLIE backbones without 
    repeated foundation-model distillation.
    \item Extensive experiments on paired and unpaired LLIE benchmarks, together with analyses on bottleneck capacity and cross-backbone transfer, demonstrate the effectiveness, compactness, and reusability of our prior.
\end{itemize}

\section{Related Work}

\subsection{Deep Learning Based LLIE}

Low-light image enhancement has been widely studied in low-level vision. Early deep methods often follow Retinex theory, decomposing images into reflectance and illumination components for enhancement~\cite{KinD, KinD++, Bread, URetinex}. Recent CNN- and Transformer-based methods~\cite{SNR, RetinexFormer, LLFormer, CIDNet} improve restoration quality by learning data-driven mappings and modeling long-range dependencies. Diffusion-based approaches~\cite{LightenDiffusion, PyDiff, GSAD, DiffLL, FourierDiff} further exploit generative priors to recover plausible details in severely dark regions. Despite their progress, these methods mainly rely on low-level observations from degraded images and may still suffer from structural distortions or color shifts when local evidence is insufficient. Our work provides existing LLIE backbones with compact, efficient high-level guidance.

\subsection{Semantic Priors for LLIE}

Semantic priors have been introduced to reduce the ambiguity of low-light restoration. Early methods~\cite{SKF, DBLP:conf/mm/FanWY020, DBLP:conf/aaai/0008LWYZYD022, DBLP:conf/cvpr/WangYDL18} use segmentation maps or object-level cues, but typically require annotations or auxiliary networks. More recent approaches~\cite{PRM, DBLP:conf/cvpr/LiLTL0JXY24, DBLP:conf/cvpr/Wang0F024} leverage large-scale pretrained models such as CLIP~\cite{Clip}, BLIP~\cite{Blip}, and Stable Diffusion~\cite{SD} to provide richer semantic guidance. However, most of them directly inject high-dimensional pretrained features into enhancement networks, which introduces task-irrelevant semantics, computational overhead, and backbone-specific fusion designs.

Recent work~\cite{SGR} also distills SAM-derived semantic priors into restoration networks without requiring SAM at inference. In contrast, we treat foundation-model semantics as privileged information used only during training. Instead of direct feature injection or deterministic feature distillation, we compress enhancement-relevant semantics into a compact bottleneck posterior and train a lightweight student to predict it from low-light inputs. The learned prior generator can be reused across different LLIE backbones without repeated foundation-model distillation. This connects knowledge distillation and information bottleneck principles~\cite{HintonKD,VapnikLUPI,TishbyIB,AlemiVIB}, but targets reusable semantic priors for efficient LLIE.

\begin{figure*}[!t]
\centering
\includegraphics[width=1\textwidth]{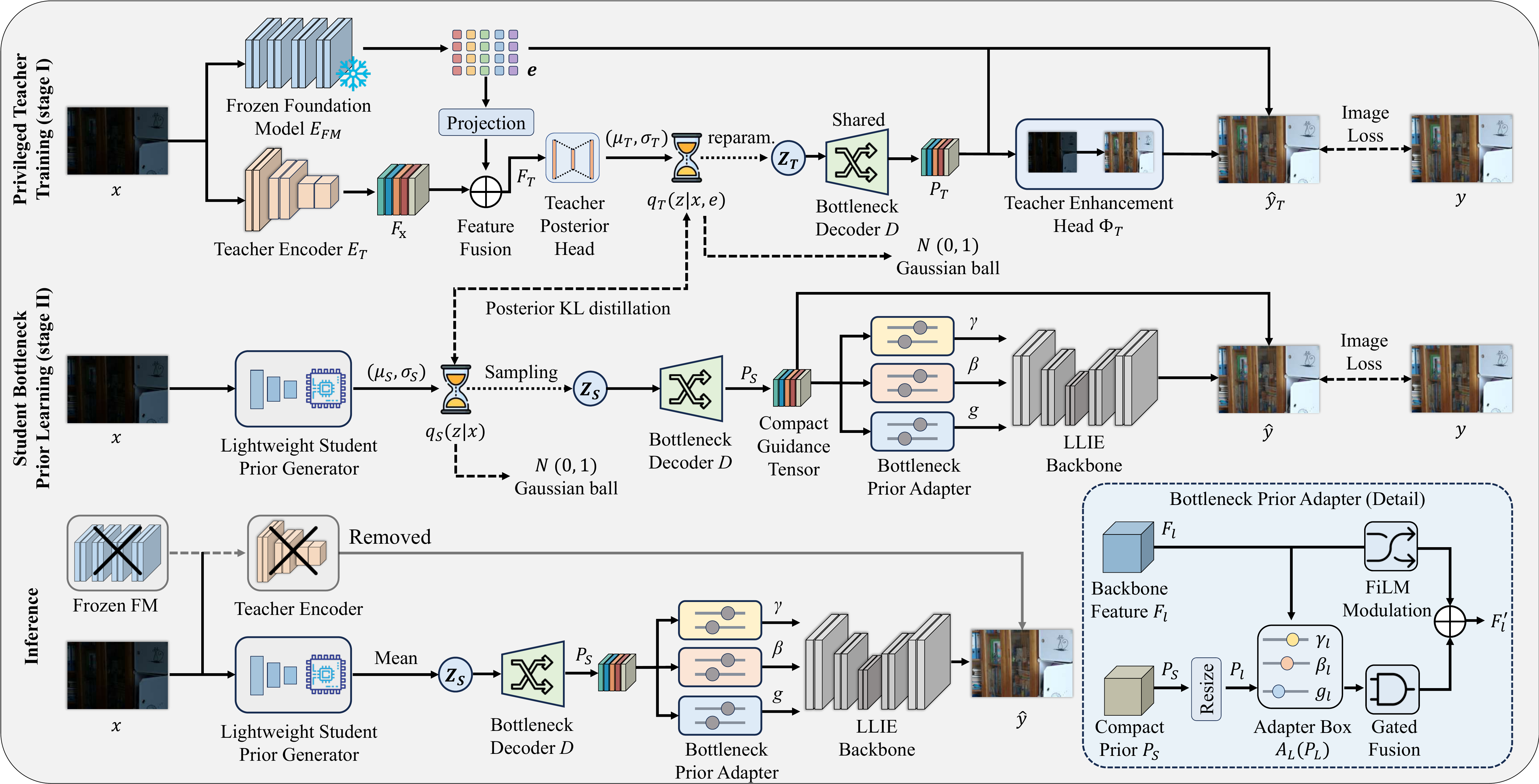}
\caption{The PSIB training and inference pipeline. In Stage I, the privileged teacher learns a compact bottleneck posterior with frozen foundation-model embeddings. In Stage II, the student learns this posterior through distillation and bottleneck regularization. At inference, the decoded prior guides the LLIE backbone without the foundation model or teacher.}
\label{fig:framework}
\end{figure*}

\section{Privileged Semantic Information Bottleneck}
\label{sec:psib}

Foundation models provide rich semantic representations that can help reduce the ambiguity of low-light enhancement. However, their representations are not specifically learned for illumination restoration and often contain substantial task-irrelevant information, such as category-level concepts, global recognition cues, and style-related variations. Directly injecting such high-dimensional features into enhancement networks may therefore introduce redundant semantics, increase computational cost, and make the fusion design dependent on a specific backbone.

Our goal is to selectively retain enhancement-relevant knowledge from foundation-model representations, exploiting their high-level semantic guidance while preserving structural and photometric cues essential for low-light restoration. Instead of treating semantic priors as deterministic feature maps to be fused into the network, we formulate them as a compact stochastic bottleneck variable. This variable should be task-sufficient, i.e., useful for recovering structures, textures, and illumination layouts, while being compact enough to discard redundant semantic and low-level details. Since foundation-model features are only used during training, we further treat them as privileged information and distill the resulting bottleneck to a lightweight student that operates without foundation models at inference time.

We now formalize this idea. Let \(x\in\mathbb{R}^{H\times W\times 3}\) denote a low-light image and \(y\in\mathbb{R}^{H\times W\times 3}\) denote its corresponding normal-light target. Let \(z\) be the latent bottleneck variable, \(D(\cdot)\) be a decoder that maps \(z\) to a compact prior tensor, and \(\phi\) be an enhancement backbone conditioned on this prior. We seek a posterior \(q(z|x)\) such that the decoded prior \(D(z)\) provides sufficient guidance for enhancing \(x\), while \(z\) carries limited redundant information from the input. This leads to the following information bottleneck objective:
\begin{equation}
\min_{q,D,\phi}
\mathbb{E}_{z\sim q(z|x)}
\left[
\mathcal{L}_{img}\big(\phi(x,D(z)),y\big)
\right]
+
\beta I(z;x),
\label{eq:ib_basic}
\end{equation}
where \(q\) denotes the posterior family, \(I(z;x)\) denotes the mutual information between \(z\) and the low-light input \(x\), and \(\beta\) controls the strength of compression. The first term encourages the latent variable to retain information sufficient for image restoration, while the second term penalizes excessive information about the input. In other words, the bottleneck discourages \(z\) from degenerating into another dense image feature or a low-level copy of the input.

The mutual information term in Eq.~\eqref{eq:ib_basic} is generally intractable. Following the variational information bottleneck principle, we introduce a simple prior distribution \(p(z)=\mathcal{N}(0,I)\). Let the aggregated posterior be \(q(z)=\int q(z|x)p_{\mathrm{data}}(x)dx\). Then the expected KL divergence between the posterior and the prior can be decomposed as:
\begin{equation}
\mathbb{E}_{x}
D_{\mathrm{KL}}\big(q(z|x)\|p(z)\big)
=
I(z;x)
+
D_{\mathrm{KL}}\big(q(z)\|p(z)\big),
\label{eq:mi_decomp}
\end{equation}
where \(D_{\mathrm{KL}}(\cdot\|\cdot)\) denotes the Kullback--Leibler divergence and the expectation is taken over the training distribution of low-light inputs. Since \(D_{\mathrm{KL}}\big(q(z)\|p(z)\big)\geq 0\), we obtain the following upper bound:
\begin{equation}
I(z;x)
\leq
\mathbb{E}_{x}
D_{\mathrm{KL}}\big(q(z|x)\|p(z)\big).
\label{eq:mi_bound}
\end{equation}
Therefore, compactness can be encouraged by regularizing the posterior distribution towards the standard Gaussian prior.

However, directly learning such a compact and task-sufficient bottleneck from low-light images alone is difficult. In severely under-exposed regions, local visual evidence is often unreliable or missing, making it ambiguous to infer object boundaries, texture continuity, and illumination structure. To address this issue, we treat foundation-model semantics as privileged information available only during training. Let \(e=E_{\mathrm{FM}}(x)\) denote the semantic embedding extracted from the low-light input by a frozen foundation-model encoder \(E_{\mathrm{FM}}\). The embedding \(e\) is not used at inference time. We introduce a privileged teacher posterior \(q_T(z|x,e)\), which has access to foundation-model semantics, and a deployed student posterior \(q_S(z|x)\), which only takes the low-light image as input.

The role of the teacher is to identify enhancement-relevant information from the foundation-model representation and compress it into the latent bottleneck. The student then learns to approximate this privileged posterior without accessing the foundation model. This leads to posterior-level semantic distillation:
\begin{equation}
\mathcal{L}_{KD}
=
D_{\mathrm{KL}}
\left(
\mathrm{sg}[q_T(z|x,e)]
\|
q_S(z|x)
\right),
\label{eq:post_kd}
\end{equation}
where \(\mathrm{sg}[\cdot]\) denotes stop-gradient. Unlike deterministic feature distillation, Eq.~\eqref{eq:post_kd} aligns both the mean and variance of the privileged posterior, providing richer supervision under the ambiguity of severely under-exposed observations, where structures, textures, and illumination are difficult to infer.

The teacher is trained to produce a compact yet restoration-sufficient privileged bottleneck. Its objective is:
\begin{equation}
\mathcal{L}_{T}
=
\mathcal{L}_{img}(\hat{y}_T,y)
+
\beta_T
D_{\mathrm{KL}}
\big(
q_T(z|x,e)\|p(z)
\big),
\label{eq:teacher_obj}
\end{equation}
where \(\hat{y}_T\) denotes the teacher enhanced output. The reconstruction term ensures that the teacher bottleneck contains useful enhancement guidance, while the KL term prevents the teacher posterior from carrying unbounded information.

The student is optimized with restoration supervision, posterior distillation, and information bottleneck compression:
\begin{equation}
\mathcal{L}_{IB}
=
D_{\mathrm{KL}}
\big(
q_S(z|x)\|p(z)
\big),
\label{eq:student_ib}
\end{equation}
\begin{equation}
\mathcal{L}_{S}
=
\mathcal{L}_{img}(\hat{y},y)
+
\lambda_{KD}\mathcal{L}_{KD}
+
\beta_S\mathcal{L}_{IB},
\label{eq:student_obj}
\end{equation}
where \(\hat{y}\) is the final output of the prior-conditioned enhancement backbone. The three terms have complementary roles. \(\mathcal{L}_{img}\) enforces restoration fidelity, \(\mathcal{L}_{KD}\) transfers privileged semantic guidance from the teacher, and \(\mathcal{L}_{IB}\) keeps the student latent compact.

In our implementation, the image restoration loss is defined as:
\begin{equation}
\mathcal{L}_{img}(\hat{y},y)
=
\|\hat{y}-y\|_1
+
\lambda_s
\big(1-\mathrm{SSIM}(\hat{y},y)\big).
\label{eq:image_loss}
\end{equation}
Other perceptual losses can also be incorporated, but we keep the main objective simple to isolate the contribution of the bottleneck prior. After training, the student posterior replaces the
teacher posterior, and the foundation model is
no longer required.

\section{Method}
\label{sec:method}

\subsection{Overview}
\label{subsec:overview}

Fig.~\ref{fig:framework} illustrates how the PSIB formulation is instantiated. The framework consists of three components: a privileged semantic teacher for learning \(q_T(z|x,e)\), a lightweight student bottleneck prior generator for predicting \(q_S(z|x)\), and bottleneck prior adapters for conditioning downstream LLIE backbones.

Training is conducted in two stages. In the first stage, the frozen foundation model extracts a semantic embedding \(e\) from the low-light image \(x\). The teacher takes both \(x\) and \(e\) as input and predicts the privileged posterior \(q_T(z|x,e)\). A latent variable sampled from this posterior is decoded into a compact prior tensor \(P_T\), which is used by the teacher enhancement head to reconstruct the normal-light target \(y\). This stage trains the teacher to compress foundation-model semantics into an enhancement-relevant bottleneck.

In the second stage, the teacher is frozen and provides posterior targets for the student. The required teacher posteriors can be computed on the fly using the frozen foundation model or precomputed offline. The student prior generator takes only the low-light image \(x\) and predicts \(q_S(z|x)\). The student posterior is supervised by the teacher posterior through Eq.~\eqref{eq:post_kd}. The sampled student latent is decoded into a compact prior tensor \(P_S\), which modulates an LLIE backbone through bottleneck prior adapters. Unless otherwise specified, the bottleneck decoder learned in the first stage is kept fixed to preserve the teacher bottleneck space, while the student generator, adapters, and LLIE backbone are optimized by Eq.~\eqref{eq:student_obj}.

At inference time, both the foundation model and the teacher are removed. Given a low-light input \(x\), the student predicts the posterior mean, which is decoded into \(P_S\). The prior tensor then modulates the enhancement backbone through lightweight adapters to produce the final output \(\hat{y}\). Therefore, PSIB provides semantic-guided enhancement without foundation-model inference.

\subsection{Teacher-Student Bottleneck Prior Learning}
\label{subsec:teacher_student}

\textbf{Teacher posterior.}
The teacher aims to extract enhancement-relevant semantic guidance from the foundation-model embedding and compress it into a stochastic bottleneck. Given the low-light image \(x\), a teacher image encoder \(E_T\) extracts visual features \(F_x=E_T(x)\). The frozen foundation-model embedding \(e\) is projected into a compatible feature representation \(\tilde{e}=\mathrm{Proj}(e)\), where \(\mathrm{Proj}(\cdot)\) denotes a linear projection. If \(e\) is a global embedding, it is spatially broadcast before fusion. The teacher feature is then obtained by \(F_T=\mathrm{Fuse}(F_x,\tilde{e})\), where \(\mathrm{Fuse}(\cdot)\) is implemented with lightweight convolutional layers.
The teacher predicts the mean and variance of a diagonal Gaussian posterior:
\begin{equation}
q_T(z|x,e)
=
\mathcal{N}
\left(
\mu_T,
\mathrm{diag}(\sigma_T^2)
\right),
\label{eq:q_teacher}
\end{equation}
where \(\mu_T=h_T^\mu(F_T)\) and \(\log\sigma_T^2=h_T^\sigma(F_T)\), with \(h_T^\mu\) and \(h_T^\sigma\) denoting teacher posterior heads. The latent variable is sampled using the reparameterization trick:
\begin{equation}
z_T
=
\mu_T+\sigma_T\odot\epsilon,
\quad
\epsilon\sim\mathcal{N}(0,I).
\label{eq:z_teacher}
\end{equation}

The bottleneck decoder maps the sampled latent variable to a compact prior tensor \(P_T=D(z_T)\), and the teacher enhancement head predicts \(\hat{y}_T=\Phi_T(x,P_T)\). The teacher is trained with Eq.~\eqref{eq:teacher_obj}. Since the teacher acts as a privileged model, \(\beta_T\) is set to a relatively small value so that the teacher can preserve sufficient guidance while still avoiding unbounded feature transmission.

\textbf{Student posterior.}
The student prior generator is designed to be lightweight and inference-efficient. It uses a lightweight student encoder \(E_S\) to extract features \(F_S=E_S(x)\) from the low-light image and predicts the bottleneck posterior:
\begin{equation}
q_S(z|x)
=
\mathcal{N}
\left(
\mu_S,
\mathrm{diag}(\sigma_S^2)
\right),
\label{eq:q_student}
\end{equation}
where \(\mu_S=h_S^\mu(F_S)\) and \(\log\sigma_S^2=h_S^\sigma(F_S)\), with \(h_S^\mu\) and \(h_S^\sigma\) denoting student posterior heads. During training, the latent variable is sampled by:
\begin{equation}
z_S
=
\mu_S+\sigma_S\odot\epsilon,
\quad
\epsilon\sim\mathcal{N}(0,I).
\label{eq:z_student}
\end{equation}
During inference, we use the posterior mean \(z_S=\mu_S\) for deterministic prediction.

The student latent is decoded by the same bottleneck decoder as \(P_S=D(z_S)\). Since both teacher and student latents are mapped through the same frozen decoder, aligning \(q_S(z|x)\) with \(q_T(z|x,e)\) directly encourages the student prior \(P_S\) to inherit the privileged bottleneck learned by the teacher. This avoids the need for additional prior reconstruction or feature matching losses.

The compact prior \(P_S\) serves as a guidance tensor rather than an enhanced image or predefined semantic maps. Through posterior distillation and bottleneck regularization, it integrates pretrained semantic knowledge with task-relevant restoration cues.

\textbf{Closed-form posterior distillation.}
For the diagonal Gaussian posteriors in Eq.~\eqref{eq:post_kd}, the KL divergence can be computed in closed form. Let \(q_T=\mathcal{N}(\mu_T,\mathrm{diag}(\sigma_T^2))\) and \(q_S=\mathcal{N}(\mu_S,\mathrm{diag}(\sigma_S^2))\). Then:
\begin{equation}
D_{\mathrm{KL}}(q_T\|q_S)
=
\frac{1}{2}\sum_i
\left[
\log\frac{\sigma_{S,i}^2}{\sigma_{T,i}^2}
+
\frac{\sigma_{T,i}^2+\Delta_i^2}{\sigma_{S,i}^2}
-1
\right].
\end{equation}
where $\Delta_i=\mu_{T,i}-\mu_{S,i}$. This posterior-level objective aligns the distributional statistics of the privileged bottleneck. Compared with deterministic distillation, it provides a compact and probabilistic form of semantic knowledge transfer.

\begin{table*}[!ht]
\centering
\begin{tabular}{l|cccc}
\hline
\multirow{2}{*}{\textbf{Method}} &
\textbf{LOL real} &
\textbf{SDSD indoor} &
\textbf{SDSD outdoor} &
\textbf{SID} \\
\cline{2-5}
& PSNR / SSIM / LPIPS & PSNR / SSIM / LPIPS & PSNR / SSIM / LPIPS & PSNR / SSIM / LPIPS \\
\hline
Restormer 
& 25.96 / 0.830 / 0.238 
& 25.37 / 0.842 / 0.128 
& 25.68 / 0.776 / 0.231 
& 21.13 / 0.590 / 0.319 \\

Restormer + PSIB 
& \textbf{29.18 / 0.893 / 0.148} 
& \textbf{28.92 / 0.897 / 0.094} 
& \textbf{30.34 / 0.858 / 0.156} 
& \textbf{23.86 / 0.671 / 0.263} \\
\hline
LLFormer 
& 27.07 / 0.825 / 0.257 
& 27.52 / 0.840 / 0.140 
& 27.99 / 0.846 / 0.287 
& 20.46 / 0.614 / 0.383 \\

LLFormer + PSIB 
& \textbf{29.52 / 0.889 / 0.169} 
& \textbf{30.44 / 0.903 / 0.106} 
& \textbf{31.18 / 0.902 / 0.188} 
& \textbf{23.74 / 0.686 / 0.322} \\
\hline
RetFormer 
& 27.70 / 0.859 / 0.166 
& 29.76 / 0.895 / 0.119 
& 29.84 / 0.877 / 0.179 
& 24.44 / 0.680 / 0.345 \\

RetFormer + PSIB 
& \textbf{30.64 / 0.904 / 0.126} 
& \textbf{31.28 / 0.921 / 0.092} 
& \textbf{32.78 / 0.912 / 0.132} 
& \textbf{25.91 / 0.716 / 0.301} \\
\hline
SNR 
& 27.33 / 0.874 / 0.150 
& 29.42 / 0.890 / 0.075 
& 28.55 / 0.863 / 0.087 
& 22.87 / 0.625 / 0.239 \\

SNR + PSIB 
& \textbf{29.11 / 0.901 / 0.119} 
& \textbf{30.89 / 0.917 / 0.062} 
& \textbf{31.21 / 0.903 / 0.072} 
& \textbf{25.14 / 0.692 / 0.203} \\
\hline
MambaIR 
& 22.79 / 0.833 / 0.226 
& 25.14 / 0.854 / 0.286 
& 27.53 / 0.851 / 0.229 
& 22.02 / 0.658 / 0.407 \\

MambaIR + PSIB 
& \textbf{27.61 / 0.884 / 0.163} 
& \textbf{28.74 / 0.896 / 0.194} 
& \textbf{30.82 / 0.899 / 0.158} 
& \textbf{24.86 / 0.705 / 0.338} \\
\hline
CIDNet 
& 27.72 / 0.884 / 0.164 
& 28.06 / 0.874 / 0.107 
& 29.16 / 0.873 / 0.101 
& 22.05 / 0.607 / 0.264 \\

CIDNet + PSIB 
& \textbf{30.75 / 0.907 / 0.121} 
& \textbf{30.93 / 0.914 / 0.083} 
& \textbf{31.49 / 0.910 / 0.069} 
& \textbf{24.97 / 0.681 / 0.211} \\
\hline
CWNet 
& 26.75 / 0.887 / 0.126 
& 27.95 / 0.889 / 0.138 
& 28.74 / 0.867 / 0.202 
& 23.12 / 0.654 / 0.341 \\

CWNet + PSIB 
& \textbf{28.98 / 0.906 / 0.103} 
& \textbf{30.18 / 0.912 / 0.106} 
& \textbf{31.24 / 0.902 / 0.149} 
& \textbf{25.21 / 0.704 / 0.296} \\
\hline
\end{tabular}
\caption{Quantitative results on paired LLIE benchmarks. PSIB is plugged into different enhancement backbones.}
\label{compare_result}
\end{table*}

\begin{figure*}[!t]
    \centering
    \includegraphics[width=1\textwidth]{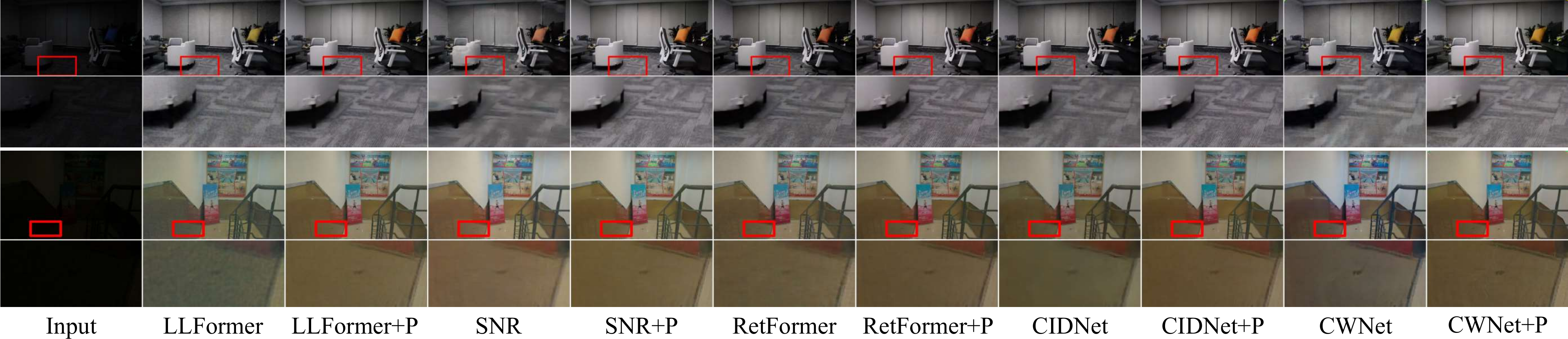}
    \caption{Visual comparisons of different low-light image enhancement methods. "+P" denotes integration with PSIB.}
    \label{visual}
\end{figure*}

\subsection{Bottleneck Prior Adapter}
\label{subsec:adapter}

The compact prior \(P_S\) needs to guide different LLIE backbones. A straightforward strategy is to concatenate \(P_S\) with the input image or intermediate features. However, this requires each backbone to reinterpret the prior from scratch and may weaken the reusability of the learned bottleneck. We therefore introduce a lightweight bottleneck prior adapter that uses \(P_S\) to modulate backbone features.

Let \(F_l\in\mathbb{R}^{C_l\times H_l\times W_l}\) denote the feature map at the \(l\)-th stage of an LLIE backbone. We first resize the prior tensor to the same spatial resolution:
\begin{equation}
P_l=\mathrm{Resize}(P_S,H_l,W_l).
\label{eq:resize_prior}
\end{equation}
A small adapter \(A_l\) predicts modulation parameters:
\begin{equation}
\gamma_l,\beta_l,g_l=A_l(P_l),
\label{eq:adapter_params}
\end{equation}
where \(\gamma_l\) and \(\beta_l\) are broadcastable scale and shift parameters for \(F_l\), and \(g_l\in[0,1]^{1\times H_l\times W_l}\) is a spatial gate broadcast along the channel dimension. The feature is first modulated in a FiLM-like manner~\cite{FiLM}:
\begin{equation}
\tilde{F}_l
=
F_l\odot(1+\gamma_l)+\beta_l,
\label{eq:film}
\end{equation}
where \(\odot\) denotes element-wise multiplication. The gated output feature is:
\begin{equation}
F_l'
=
g_l\odot \tilde{F}_l
+
(1-g_l)\odot F_l.
\label{eq:gated_film}
\end{equation}

The gate controls the strength of prior intervention at each spatial location. When the bottleneck prior provides useful guidance, the adapter can emphasize prior-conditioned features. When the prior is less informative, the adapter preserves the original backbone representation. This design prevents the compact prior from dominating the enhancement process and allows the backbone to remain effective.

The adapters use lightweight \(1\times1\) and depth-wise convolutions and are inserted after the stem, before encoder downsampling, and at the bottleneck, leaving the decoder unchanged. These backbone-specific adapters map the shared prior to backbone features, decoupling prior learning from backbone design.

The final enhanced image is obtained by the prior-conditioned backbone:
\begin{equation}
\hat{y}=\phi(x,P_S).
\label{eq:final_output}
\end{equation}
No foundation-model feature extraction or teacher inference is required during deployment.

\begin{table}[t]
\centering
\begin{tabular}{lc}
\hline
\textbf{Method} & \textbf{DICM / LIME / MEF / NPE / VV} \\
\hline
Restormer & 6.38 / 8.26 / 6.15 / 6.79 / 2.62 \\
Restormer + PSIB & \textbf{5.34 / 5.88 / 4.41 / 5.82 / 2.45} \\
\hline
LLFormer & 5.93 / 9.10 / 5.43 / 6.82 / 2.62 \\
LLFormer + PSIB & \textbf{5.41 / 5.57 / 4.39 / 6.69 / 2.54} \\
\hline
RetFormer & 3.85 / 4.10 / 3.67 / 3.94 / 2.94 \\
RetFormer + PSIB & \textbf{3.39 / 3.84 / 3.44 / 2.98 / 2.53} \\
\hline
SNR & 3.81 / 3.94 / 3.53 / 3.87 / 3.09 \\
SNR + PSIB & \textbf{3.16 / 3.03 / 3.42 / 3.72 / 2.48} \\
\hline
MambaIR & 7.83 / 9.53 / 8.36 / 7.31 / 3.48 \\
MambaIR + PSIB & \textbf{5.31 / 5.81 / 4.52 / 6.67 / 2.48} \\
\hline
CIDNet & 3.79 / 4.13 / 3.56 / 3.74 / 3.21 \\
CIDNet + PSIB & \textbf{3.34 / 3.94 / 3.40 / 2.98 / 2.48} \\
\hline
CWNet & 4.12 / 4.68 / 3.89 / 4.02 / 2.97 \\
CWNet + PSIB & \textbf{3.61 / 4.02 / 3.42 / 3.51 / 2.49} \\
\hline
\end{tabular}
\caption{NIQE results on unpaired datasets. Lower values indicate better perceptual naturalness.}
\label{tab:niqe}
\end{table}

\begin{table}[t]
\centering
\begin{tabular}{lcc}
\hline
\textbf{Method} & \textbf{PSNR / SSIM} & \textbf{+Params} \\
\hline
LLFormer & 20.46 / 0.614 & 0 \\
LLFormer + SKF & 20.85 / 0.615 & 68.04M \\
LLFormer + PTGRM & 20.99 / 0.616 & 0.67M + CLIP \\
LLFormer + PSIB & \textbf{23.74 / 0.686} & \textbf{0.027M} \\
\hline
SNR & 22.87 / 0.625 & 0 \\
SNR + SKF & 22.95 / 0.628 & 66.20M \\
SNR + PTGRM & 23.34 / 0.630 & 0.67M + CLIP \\
SNR + PSIB & \textbf{25.14 / 0.692} & \textbf{0.027M} \\
\hline
\end{tabular}
\caption{Comparison with semantic-guided enhancement modules on SID. ``+Params'' denotes additional parameters.}
\label{tab:performance_comparison_vertical}
\end{table}

\begin{table}[t]
\centering
\begin{tabular}{lcccc}
\toprule
\textbf{Metric} & Restormer & LLFormer & SNR & + PSIB \\
\midrule
Param. (M) & 26.13 & 13.13 & 39.12 & +0.027 \\
FLOPs (G) & 107.94 & 10.60 & 18.34 & +0.71 \\
Speed (s) & 0.045 & 0.048 & 0.029 & +0.002 \\
\bottomrule
\end{tabular}
\caption{Parameters, FLOPs, and inference speed, along with the additional cost introduced by PSIB.}
\label{tab:efficient}
\end{table}

\section{Experiments}

\subsection{Datasets and Settings}

We evaluate PSIB on paired and unpaired LLIE benchmarks. For paired evaluation, we use LOL-real~\cite{LOL-v2}, SDSD~\cite{SDSD} indoor/outdoor, and SID~\cite{SID}. For unpaired evaluation, we use DICM~\cite{DICM}, LIME~\cite{LIME}, MEF~\cite{MEF}, NPE~\cite{NPE}, and VV~\cite{VV}. We report PSNR, SSIM~\cite{SSIM}, and LPIPS~\cite{LPIPS} on paired datasets, and NIQE~\cite{NIQE} on unpaired datasets.

Our training follows the two-stage PSIB pipeline. In Stage I, the privileged teacher is trained with frozen CLIP-ViT/L~\cite{Clip} embeddings. In Stage II, the teacher is frozen and provides posterior targets for the student. Unless otherwise specified, the bottleneck decoder learned in Stage I is fixed, and the student prior generator, bottleneck prior adapters, and downstream backbone are optimized jointly. We set \(\beta_T=1\times10^{-5}\), \(\lambda_{KD}=0.5\), \(\beta_S=5\times10^{-5}\), and \(\lambda_s=0.2\). The bottleneck latent has \(C_z=8\) channels at \(H/16\times W/16\), and the decoded prior has \(C_p=16\) channels. We use Adam~\cite{Adam} with an initial learning rate of \(1\times10^{-4}\) and cosine annealing~\cite{cosin}. For fair comparison, each backbone and its PSIB variant follow identical data splits, augmentation, initialization, and training schedules. During inference, no foundation model or teacher is used.

\begin{table}[t]
\centering
\begin{tabular}{l|cc}
\hline
\multirow{2}{*}{\textbf{Variant}} & \textbf{SNR} & \textbf{LLFormer} \\
\cline{2-3}
& PSNR / SSIM & PSNR / SSIM \\
\hline
Backbone & 27.33 / 0.874 & 27.07 / 0.825 \\
+ Adapter only & 27.58 / 0.879 & 27.40 / 0.834 \\
+ Deterministic prior & 28.31 / 0.891 & 28.63 / 0.866 \\
PSIB w/o \( \mathcal{L}_{KD} \) & 28.02 / 0.885 & 28.18 / 0.855 \\
PSIB w/o \( \mathcal{L}_{IB} \) & 28.67 / 0.895 & 29.02 / 0.878 \\
PSIB full & \textbf{29.11 / 0.901} & \textbf{29.52 / 0.889} \\
\hline
\end{tabular}
\caption{Ablation study of PSIB on LOL-real. }
\label{tab:ablation_psib}
\end{table}

\begin{table}[t]
\centering
\begin{tabular}{lcc}
\hline
Variant & SNR & LLFormer \\
\hline
Backbone & 27.33 / 0.874 & 27.07 / 0.825 \\
Adapter only & 27.58 / 0.879 & 27.40 / 0.834 \\
PSIB w/o FM & 28.08 / 0.887 & 28.21 / 0.858 \\
PSIB w/ CLIP feature & 29.11 / 0.901 & 29.52 / 0.889 \\
\hline
\end{tabular}
\caption{Effect of privileged semantic information on LOL-real.}
\label{tab:SI}
\end{table}

\begin{table}[!ht]
\centering
\begin{tabular}{l|cc}
\hline
\textbf{Backbone} & \textbf{Baseline} & \textbf{Frozen PSIB Prior} \\
\hline
Restormer & 25.96 / 0.830 & 28.62 / 0.887 \\
LLFormer & 27.07 / 0.825 & 28.91 / 0.873 \\
SNR & 27.33 / 0.874 & 29.11 / 0.901 \\
CIDNet & 27.72 / 0.884 & 29.18 / 0.895 \\
CWNet & 26.75 / 0.887 & 28.23 / 0.895 \\
\hline
\end{tabular}
\caption{Cross-backbone transfer on LOL-real. The student prior generator is distilled with SNR and kept frozen when transferred to other backbones.}
\label{tab:transfer}
\end{table}

\subsection{Main Results}

We plug PSIB into seven LLIE backbones: Restormer~\cite{Restormer}, LLFormer~\cite{LLFormer}, RetinexFormer~\cite{RetinexFormer}, SNR~\cite{SNR}, MambaIR~\cite{MambaIR}, CIDNet~\cite{CIDNet}, and CWNet~\cite{CWNet}. Table~\ref{compare_result} and Fig.~\ref{visual} demonstrate the effectiveness of PSIB across different backbones. The gains are especially significant on challenging datasets such as SDSD outdoor and SID, indicating that the compact bottleneck prior provides effective guidance under severe illumination degradation.

Table~\ref{tab:niqe} reports NIQE results on unpaired datasets. PSIB consistently reduces NIQE across different backbones, showing improved perceptual naturalness and generalization. We further compare PSIB with representative semantic-guided enhancement modules, including SKF~\cite{SKF} and PTGRM~\cite{PRM}. As shown in Table~\ref{tab:performance_comparison_vertical}, PSIB achieves better enhancement quality with fewer additional parameters and no foundation-model inference during deployment. Efficiency results in Table~\ref{tab:efficient} further show that PSIB introduces only minor overhead.

\subsection{Ablation Studies}

We summarize the main ablations in Table~\ref{tab:ablation_psib}. Adding a parameter-matched gated FiLM adapter brings limited improvement, indicating that the gains are not merely due to extra parameters. The deterministic variant removes the log-variance prediction head and replaces posterior KL with mean-only MSE, keeping the latent dimension and remaining settings unchanged. Full PSIB outperforms this variant by 0.80 and 0.89 dB on SNR and LLFormer, respectively, supporting posterior-level distillation. Removing KD or IB also degrades performance, demonstrating their complementary contributions to privileged prior learning.

\textbf{Privileged semantic information.}
We further examine the role of privileged semantics in Table~\ref{tab:SI}. The no-FM variant retains the teacher-student pipeline and improves SNR and LLFormer by 0.75 and 1.14 dB, respectively. Introducing CLIP features yields further gains of 1.03 and 1.31 dB, demonstrating the contribution of privileged semantic guidance beyond compact prior learning and additional teacher supervision.

\textbf{Cross-backbone transfer.}
To verify reusability, we distill the student prior generator with SNR and freeze it when transferring to other backbones, training only the adapters and downstream backbone. Table~\ref{tab:transfer} shows consistent improvements across unseen backbones, demonstrating the transferability of the learned prior.

\section{Conclusion}

This paper presents PSIB, a privileged semantic information bottleneck framework for efficient low-light image enhancement. Through posterior-level distillation and information bottleneck regularization, PSIB transfers foundation-model knowledge into a compact, reusable prior without requiring foundation models at inference. Extensive experiments on paired and unpaired benchmarks demonstrate consistent improvements across diverse LLIE backbones with negligible inference overhead. Despite additional training costs, the learned prior can be reused across different backbones without repeated foundation-model distillation. Future work will explore more efficient prior learning and broader generalization across foundation models and degradation scenarios.

\section*{Acknowledgments}

This research is supported by the National Key R\&D 
Program of China (No. 2022ZD0115902), the National Natural 
Science Foundation of China (Nos. 62272017 and 62672015), 
the Beijing Natural Science Foundation (Nos. L232065 and 
L232135), the Beijing Municipal Science \& Technology 
Commission (No. Z221100007422005), and the High-Performance 
Computing Center of Hangzhou International Innovation 
Institute, Beihang University.

\bibliography{aaai2027}

@inproceedings{KinD,
  author       = {Yonghua Zhang and
                  Jiawan Zhang and
                  Xiaojie Guo},
  title        = {Kindling the Darkness: {A} Practical Low-light Image Enhancer},
  booktitle    = {ACMMM},
  pages        = {1632--1640},
  year         = {2019},
}

@inproceedings{URetinex,
  author       = {Wenhui Wu and
                  Jian Weng and
                  Pingping Zhang and
                  Xu Wang and
                  Wenhan Yang and
                  Jianmin Jiang},
  title        = {URetinex-Net: Retinex-based Deep Unfolding Network for Low-light Image
                  Enhancement},
  booktitle    = {CVPR},
  pages        = {5891--5900},
  year         = {2022},
}

@article{Bread,
  author       = {Xiaojie Guo and
                  Qiming Hu},
  title        = {Low-light Image Enhancement via Breaking Down the Darkness},
  journal      = {Int. J. Comput. Vis.},
  volume       = {131},
  number       = {1},
  pages        = {48--66},
  year         = {2023},
}

@article{KinD++,
  author       = {Yonghua Zhang and
                  Xiaojie Guo and
                  Jiayi Ma and
                  Wei Liu and
                  Jiawan Zhang},
  title        = {Beyond Brightening Low-light Images},
  journal      = {Int. J. Comput. Vis.},
  volume       = {129},
  number       = {4},
  pages        = {1013--1037},
  year         = {2021},
}

@inproceedings{SNR,
  author       = {Xiaogang Xu and
                  Ruixing Wang and
                  Chi{-}Wing Fu and
                  Jiaya Jia},
  title        = {SNR-Aware Low-light Image Enhancement},
  booktitle    = {CVPR},
  pages        = {17693--17703},
  year         = {2022},
}

@inproceedings{RetinexFormer,
  author       = {Yuanhao Cai and
                  Hao Bian and
                  Jing Lin and
                  Haoqian Wang and
                  Radu Timofte and
                  Yulun Zhang},
  title        = {Retinexformer: One-stage Retinex-based Transformer for Low-light Image
                  Enhancement},
  booktitle    = {ICCV},
  pages        = {12470--12479},
  year         = {2023},
}

@inproceedings{LLFormer,
  author       = {Tao Wang and
                  Kaihao Zhang and
                  Tianrun Shen and
                  Wenhan Luo and
                  Bj{\"{o}}rn Stenger and
                  Tong Lu},
  title        = {Ultra-High-Definition Low-Light Image Enhancement: {A} Benchmark and
                  Transformer-Based Method},
  booktitle    = {AAAI},
  pages        = {2654--2662},
  year         = {2023},
}

@inproceedings{CIDNet,
  author       = {Qingsen Yan and
                  Yixu Feng and
                  Cheng Zhang and
                  Guansong Pang and
                  Kangbiao Shi and
                  Peng Wu and
                  Wei Dong and
                  Jinqiu Sun and
                  Yanning Zhang},
  title        = {{HVI:} {A} New Color Space for Low-light Image Enhancement},
    booktitle    = {CVPR},
    pages={5678--5687},
  year         = {2025},
}

@inproceedings{LightenDiffusion,
  author       = {Hai Jiang and
                  Ao Luo and
                  Xiaohong Liu and
                  Songchen Han and
                  Shuaicheng Liu},
  title        = {LightenDiffusion: Unsupervised Low-Light Image Enhancement with Latent-Retinex
                  Diffusion Models},
  booktitle    = {ECCV},
  volume       = {15106},
  pages        = {161--179},
  year         = {2024},
}

@inproceedings{PyDiff,
  author       = {Dewei Zhou and
                  Zongxin Yang and
                  Yi Yang},
  title        = {Pyramid Diffusion Models for Low-light Image Enhancement},
  booktitle    = {IJCAI},
  pages        = {1795--1803},
  year         = {2023},
}

@inproceedings{GSAD,
  author       = {Jinhui Hou and
                  Zhiyu Zhu and
                  Junhui Hou and
                  Hui Liu and
                  Huanqiang Zeng and
                  Hui Yuan},
  title        = {Global Structure-Aware Diffusion Process for Low-light Image Enhancement},
  booktitle    = {NeurIPS},
  year         = {2023},
}

@article{DiffLL,
  author       = {Hai Jiang and
                  Ao Luo and
                  Haoqiang Fan and
                  Songchen Han and
                  Shuaicheng Liu},
  title        = {Low-Light Image Enhancement with Wavelet-Based Diffusion Models},
  journal      = {{ACM} Trans. Graph.},
  volume       = {42},
  number       = {6},
  pages        = {238:1--238:14},
  year         = {2023},
}

@inproceedings{FourierDiff,
  author       = {Xiaoqian Lv and
                  Shengping Zhang and
                  Chenyang Wang and
                  Yichen Zheng and
                  Bineng Zhong and
                  Chongyi Li and
                  Liqiang Nie},
  title        = {Fourier Priors-Guided Diffusion for Zero-Shot Joint Low-Light Enhancement
                  and Deblurring},
  booktitle    = {CVPR},
  pages        = {25378--25388},
  year         = {2024},
}

@inproceedings{DBLP:conf/mm/FanWY020,
  author       = {Minhao Fan and
                  Wenjing Wang and
                  Wenhan Yang and
                  Jiaying Liu},
  title        = {Integrating Semantic Segmentation and Retinex Model for Low-Light
                  Image Enhancement},
  booktitle    = {ACMMM},
  pages        = {2317--2325},
  year         = {2020},
}

@inproceedings{DBLP:conf/cvpr/WangYDL18,
  author       = {Xintao Wang and
                  Ke Yu and
                  Chao Dong and
                  Chen Change Loy},
  title        = {Recovering Realistic Texture in Image Super-Resolution by Deep Spatial
                  Feature Transform},
  booktitle    = {CVPR},
  pages        = {606--615},
  year         = {2018},
}

@inproceedings{SKF,
  author       = {Yuhui Wu and
                  Chen Pan and
                  Guoqing Wang and
                  Yang Yang and
                  Jiwei Wei and
                  Chongyi Li and
                  Heng Tao Shen},
  title        = {Learning Semantic-Aware Knowledge Guidance for Low-Light Image Enhancement},
  booktitle    = {CVPR},
  pages        = {1662--1671},
  year         = {2023},
}

@inproceedings{DBLP:conf/aaai/0008LWYZYD022,
  author       = {Dong Liang and
                  Ling Li and
                  Mingqiang Wei and
                  Shuo Yang and
                  Liyan Zhang and
                  Wenhan Yang and
                  Yun Du and
                  Huiyu Zhou},
  title        = {Semantically Contrastive Learning for Low-Light Image Enhancement},
  booktitle    = {AAAI},
  pages        = {1555--1563},
  year         = {2022},
}

@inproceedings{PRM,
  author       = {Xiaogang Xu and
                  Shu Kong and
                  Tao Hu and
                  Zhe Liu and
                  Hujun Bao},
  title        = {Boosting Image Restoration via Priors from Pre-Trained Models},
  booktitle    = {CVPR},
  pages        = {2900--2909},
  year         = {2024},
}

@inproceedings{DBLP:conf/cvpr/LiLTL0JXY24,
  author       = {Jinlong Li and
                  Baolu Li and
                  Zhengzhong Tu and
                  Xinyu Liu and
                  Qing Guo and
                  Felix Juefei{-}Xu and
                  Runsheng Xu and
                  Hongkai Yu},
  title        = {Light the Night: {A} Multi-Condition Diffusion Framework for Unpaired
                  Low-Light Enhancement in Autonomous Driving},
  booktitle    = {CVPR},
  pages        = {15205--15215},
  year         = {2024},
}

@inproceedings{DBLP:conf/cvpr/Wang0F024,
  author       = {Wenjing Wang and
                  Huan Yang and
                  Jianlong Fu and
                  Jiaying Liu},
  title        = {Zero-Reference Low-Light Enhancement via Physical Quadruple Priors},
  booktitle    = {CVPR},
  pages        = {26057--26066},
  year         = {2024},
}

@inproceedings{Clip,
  author       = {Alec Radford and
                  Jong Wook Kim and
                  Chris Hallacy and
                  Aditya Ramesh and
                  Gabriel Goh and
                  Sandhini Agarwal and
                  Girish Sastry and
                  Amanda Askell and
                  Pamela Mishkin and
                  Jack Clark and
                  Gretchen Krueger and
                  Ilya Sutskever},
  title        = {Learning Transferable Visual Models From Natural Language Supervision},
  booktitle    = {ICML},
  volume       = {139},
  pages        = {8748--8763},
  year         = {2021},
}

@inproceedings{Blip,
  author       = {Junnan Li and
                  Dongxu Li and
                  Caiming Xiong and
                  Steven C. H. Hoi},
  title        = {{BLIP:} Bootstrapping Language-Image Pre-training for Unified Vision-Language
                  Understanding and Generation},
  booktitle    = {ICML},
  volume       = {162},
  pages        = {12888--12900},
  year         = {2022},
}

@inproceedings{SD,
  author       = {Robin Rombach and
                  Andreas Blattmann and
                  Dominik Lorenz and
                  Patrick Esser and
                  Bj{\"{o}}rn Ommer},
  title        = {High-Resolution Image Synthesis with Latent Diffusion Models},
  booktitle    = {CVPR},
  pages        = {10674--10685},
  year         = {2022},
}

@inproceedings{Restormer,
  author       = {Syed Waqas Zamir and
                  Aditya Arora and
                  Salman Khan and
                  Munawar Hayat and
                  Fahad Shahbaz Khan and
                  Ming{-}Hsuan Yang},
  title        = {Restormer: Efficient Transformer for High-Resolution Image Restoration},
  booktitle    = {CVPR},
  pages        = {5718--5729},
  year         = {2022},
}

@inproceedings{MambaIR,
  author       = {Hang Guo and
                  Jinmin Li and
                  Tao Dai and
                  Zhihao Ouyang and
                  Xudong Ren and
                  Shu{-}Tao Xia},
  title        = {MambaIR: {A} Simple Baseline for Image Restoration with State-Space
                  Model},
  booktitle    = {ECCV},
  volume       = {15076},
  pages        = {222--241},
  year         = {2024},
}

@article{LOL-v2,
  author       = {Wenhan Yang and
                  Wenjing Wang and
                  Haofeng Huang and
                  Shiqi Wang and
                  Jiaying Liu},
  title        = {Sparse Gradient Regularized Deep Retinex Network for Robust Low-Light
                  Image Enhancement},
  journal      = {{IEEE} Trans. Image Process.},
  volume       = {30},
  pages        = {2072--2086},
  year         = {2021},
}

@inproceedings{SDSD,
  author       = {Ruixing Wang and
                  Xiaogang Xu and
                  Chi{-}Wing Fu and
                  Jiangbo Lu and
                  Bei Yu and
                  Jiaya Jia},
  title        = {Seeing Dynamic Scene in the Dark: {A} High-Quality Video Dataset with
                  Mechatronic Alignment},
  booktitle    = {ICCV},
  pages        = {9680--9689},
  year         = {2021},
}

@inproceedings{SID,
  author       = {Chen Chen and
                  Qifeng Chen and
                  Jia Xu and
                  Vladlen Koltun},
  title        = {Learning to See in the Dark},
  booktitle    = {CVPR},
  pages        = {3291--3300},
  year         = {2018},
}

@article{DICM,
  author       = {Chulwoo Lee and
                  Chul Lee and
                  Chang{-}Su Kim},
  title        = {Contrast Enhancement Based on Layered Difference Representation of
                  2D Histograms},
  journal      = {{IEEE} Trans. Image Process.},
  volume       = {22},
  number       = {12},
  pages        = {5372--5384},
  year         = {2013},
}

@article{LIME,
  author       = {Xiaojie Guo and
                  Yu Li and
                  Haibin Ling},
  title        = {{LIME:} Low-Light Image Enhancement via Illumination Map Estimation},
  journal      = {{IEEE} Trans. Image Process.},
  volume       = {26},
  number       = {2},
  pages        = {982--993},
  year         = {2017},
}

@article{VV,
  author       = {Vassilios Vonikakis and
                  Rigas Kouskouridas and
                  Antonios Gasteratos},
  title        = {On the evaluation of illumination compensation algorithms},
  journal      = {Multim. Tools Appl.},
  volume       = {77},
  number       = {8},
  pages        = {9211--9231},
  year         = {2018},
}

@article{MEF,
  author       = {Kede Ma and
                  Kai Zeng and
                  Zhou Wang},
  title        = {Perceptual Quality Assessment for Multi-Exposure Image Fusion},
  journal      = {{IEEE} Trans. Image Process.},
  volume       = {24},
  number       = {11},
  pages        = {3345--3356},
  year         = {2015},
}

@article{NPE,
  author       = {Shuhang Wang and
                  Jin Zheng and
                  Hai{-}Miao Hu and
                  Bo Li},
  title        = {Naturalness Preserved Enhancement Algorithm for Non-Uniform Illumination
                  Images},
  journal      = {{IEEE} Trans. Image Process.},
  volume       = {22},
  number       = {9},
  pages        = {3538--3548},
  year         = {2013},
}

@article{SSIM,
  author       = {Zhou Wang and
                  Alan C. Bovik and
                  Hamid R. Sheikh and
                  Eero P. Simoncelli},
  title        = {Image quality assessment: from error visibility to structural similarity},
  journal      = {{IEEE} Trans. Image Process.},
  volume       = {13},
  number       = {4},
  pages        = {600--612},
  year         = {2004},
}

@inproceedings{LPIPS,
  author       = {Richard Zhang and
                  Phillip Isola and
                  Alexei A. Efros and
                  Eli Shechtman and
                  Oliver Wang},
  title        = {The Unreasonable Effectiveness of Deep Features as a Perceptual Metric},
  booktitle    = {CVPR},
  pages        = {586--595},
  year         = {2018},
}

@article{NIQE,
  author       = {Anish Mittal and
                  Rajiv Soundararajan and
                  Alan C. Bovik},
  title        = {Making a "Completely Blind" Image Quality Analyzer},
  journal      = {{IEEE} Signal Process. Lett.},
  volume       = {20},
  number       = {3},
  pages        = {209--212},
  year         = {2013},
}

@inproceedings{cosin,
  author       = {Ilya Loshchilov and
                  Frank Hutter},
  title        = {{SGDR:} Stochastic Gradient Descent with Warm Restarts},
  booktitle    = {ICLR},
  year         = {2017},
}

@inproceedings{Adam,
  author       = {Diederik P. Kingma and
                  Jimmy Ba},
  title        = {Adam: {A} Method for Stochastic Optimization},
  booktitle    = {ICLR},
  year         = {2015},
}

@inproceedings{SGR,
  author       = {Quan Zhang and
                  Xiaoyu Liu and
                  Wei Li and
                  Hanting Chen and
                  Junchao Liu and
                  Jie Hu and
                  Zhiwei Xiong and
                  Chun Yuan and
                  Yunhe Wang},
  title        = {Distilling Semantic Priors from {SAM} to Efficient Image Restoration
                  Models},
  booktitle    = {CVPR},
  pages        = {25409--25419},
  year         = {2024},
}

@inproceedings{CWNet,
  author       = {Tongshun Zhang and
                  Pingping Liu and
                  Yubing Lu and
                  Mengen Cai and
                  Zijian Zhang and
                  Zhe Zhang and
                  Qiuzhan Zhou},
  title        = {CWNet: Causal Wavelet Network for Low-Light Image Enhancement},
  booktitle    = {ICCV},
  pages        = {8789--8799},
  year         = {2025},
}

@inproceedings{SAM,
  author       = {Alexander Kirillov and
                  Eric Mintun and
                  Nikhila Ravi and
                  Hanzi Mao and
                  Chlo{\'{e}} Rolland and
                  Laura Gustafson and
                  Tete Xiao and
                  Spencer Whitehead and
                  Alexander C. Berg and
                  Wan{-}Yen Lo and
                  Piotr Doll{\'{a}}r and
                  Ross B. Girshick},
  title        = {Segment Anything},
  booktitle    = {ICCV},
  pages        = {3992--4003},
  year         = {2023},
}

@article{HintonKD,
  title={Distilling the knowledge in a neural network},
  author={Hinton, Geoffrey and Vinyals, Oriol and Dean, Jeff},
  journal={arXiv preprint arXiv:1503.02531},
  year={2015}
}

@article{TishbyIB,
  title={The information bottleneck method},
  author={Tishby, Naftali and Pereira, Fernando C and Bialek, William},
  journal={arXiv preprint physics/0004057},
  year={2000}
}

@inproceedings{AlemiVIB,
  author       = {Alexander A. Alemi and
                  Ian Fischer and
                  Joshua V. Dillon and
                  Kevin Murphy},
  title        = {Deep Variational Information Bottleneck},
  booktitle    = {ICLR},
  year         = {2017},
}

@article{VapnikLUPI,
  title={A new learning paradigm: Learning using privileged information},
  author={Vapnik, Vladimir and Vashist, Akshay},
  journal={Neural networks},
  volume={22},
  number={5-6},
  pages={544--557},
  year={2009},
}

@inproceedings{FiLM,
  author       = {Ethan Perez and
                  Florian Strub and
                  Harm de Vries and
                  Vincent Dumoulin and
                  Aaron C. Courville},
  title        = {FiLM: Visual Reasoning with a General Conditioning Layer},
  booktitle    = {AAAI},
  pages        = {3942--3951},
  year         = {2018},
}


\end{document}